\documentclass[11pt]{article}
\usepackage[margin=1in]{geometry}
\usepackage{booktabs,amsmath,amssymb,graphicx,xcolor}
\usepackage[numbers]{natbib}
\usepackage{pgfplots}
\pgfplotsset{compat=1.18}
\usepackage[colorlinks=true,allcolors=blue!50!black]{hyperref}
\usepackage{xurl}
\title{Evaluating LoRA on Visual Spatial Reasoning with\\
Matched, Shuffled, Blank, and Text-Only Inputs}
\author{Khagendra Khatri\\
Independent Researcher, California, USA\\
\texttt{khagendrakhatridev@gmail.com}\\
ORCID: 0009-0004-3935-5404}
\date{}

\begin{document}
\maketitle

\begin{abstract}
On the Visual Spatial Reasoning (VSR) benchmark, what changes after
fine-tuning when a model receives the original image, a substitute image,
a blank image, or only the statement? I evaluate Qwen2-VL-7B and
SmolVLM2-2.2B before LoRA adaptation and after three fresh training runs
per family. Across 2,195 test statements, matched-image accuracy rises by
5.06 percentage points at 7B (paired image-cluster 95\% CI $[3.53,6.61]$)
and 3.16 points at 2B ($[1.98,4.32]$). With one fixed image shuffle, the
matched-minus-shuffled gap widens by 4.40 points ($[2.77,6.05]$) and
3.16 points ($[1.84,4.50]$), respectively. Shuffled accuracy changes
little. On the 1,674 rows whose source image is absent from the full
training manifest, matched gains persist at $+4.56$ $[2.74,6.37]$ (7B)
and $+2.75$ $[1.41,4.07]$ (2B) points. The control predictions reveal a
strong preference for one answer that depends on the checkpoint and input
format. At 7B, the base checkpoint answers false on every blank-image and
text-only input. After tuning, it answers true on 8.0--9.7\% of
blank-image inputs and 24.7--30.1\% of text-only inputs. Relation
substitutions elicit more answer changes in both families. On pairs
scored as invariant to horizontal reflection, answer agreement stays near
89\% while agreement with both assigned labels rises. The edited labels
lack independent human validation. No evaluation image--statement pair
occurs in the training manifest, although 491 of 2,195 evaluation rows
(22.4\%) share a source image with the training partition.
\end{abstract}

\section{Introduction}

Visual Spatial Reasoning (VSR) asks whether a statement about the spatial
relation between objects is true of a photograph \citep{liu2023vsr}. An
image shuffle changes what its accuracy score means. The model sees a
different photograph, while the evaluator retains the verdict assigned to
the original. A low score under shuffle can arise when the model gives
almost every statement the same answer. To interpret a change after
fine-tuning, it therefore matters which answers the model gives under each
input condition.

I audit supervised LoRA adaptation \citep{hu2022lora} on one VSR test
partition. The main comparisons use Qwen2-VL-7B-Instruct
\citep{wang2024qwen2vl} and SmolVLM2-2.2B-Instruct
\citep{marafioti2025smolvlm2}. Within each family, three fresh training
runs share a manifest, a training/validation split, and a base checkpoint.
Each checkpoint answers the same statements with the matched image, a fixed
shuffled image, a uniform blank image, and no image. The change in the
matched-minus-shuffled gap equals the matched accuracy change minus the
shuffled accuracy change. Reporting both components and the predicted
answers shows how much each condition contributes to the observed gap
change. An earlier adapter per family and a single Qwen3-VL-8B-Instruct run
\citep{bai2025qwen3vl} provide descriptive comparisons.

A second comparison follows the two answers a checkpoint gives when the
relation wording changes or the image is mirrored. For each edit, I report
whether the verdict changes and whether each verdict matches its assigned
label. The distinction matters most on reflection-invariant statements. A
model that gives the same wrong answer twice exhibits perfect agreement on
that pair. The edit rules specify which labels to score, and their
item-level validity remains an open question.

\paragraph{Relationship to the companion paper.}
The companion paper, \emph{What Do Orientation Errors Measure?}
\citep{khatri2027orientation}, studies the interpretation of VSR
orientation errors. The papers share all 2,195 test statements and 1,874
source images. The 103 originals used in the facing-antonym appendix also
occur in the companion's 137-statement orientation subset. Its archived
Qwen2-VL comparison (80.9\% to 84.7\%) and its SmolVLM2 comparison use
different checkpoints. The earlier adapters evaluated here score 82.4\%
and 76.5\% under the present protocol. This paper adds the three fresh
runs per family, four input conditions, and relation-substitution and
reflection comparisons. The appendix applies the companion's observation
that \emph{facing} and \emph{facing away} can both be false.

\section{Related work}

Prior work already evaluates the effect of replacing or withholding visual
input. \citet{zafar2026beyond} use a real-minus-shuffled accuracy score in
medical multimodal reasoning. \citet{lan2026seeing} examine the sensitivity
of benchmark performance to visual interventions. In spatial reasoning,
\citet{liao2026decodable} use blank images to test whether behavior
attributed to vision persists without scene content.
Here the quantity of interest is the \emph{change} in a fixed-shuffle gap
after ordinary supervised adaptation. The blank and text-only conditions
show how those same checkpoints behave when the image pathway receives an
empty image or the model receives no image.

Controlled spatial evaluation long predates these controls.
\citet{kamath2023whatsup} vary spatial relations while holding object
identity fixed and find fine-tuning insufficient on their corpora;
Winoground requires joint correctness over paired image--caption
combinations \citep{thrush2022winoground}, and VALSE builds linguistic
foils whose edited examples need valid semantic interpretations
\citep{parcalabescu2022valse}. \citet{stogiannidis2025mindgap} benchmark
spatial reasoning across relation types. Closest to this study,
\citet{xie2025vsre} diagnose language over-sensitivity and visual
positional under-sensitivity on VSR itself and mitigate them with expanded
training data and a merged vision encoder. We instead audit an ordinary
LoRA recipe, unchanged, across repeated seeds and input controls.
VisualFLIP examines whether predictions follow edits to task-critical
evidence \citep{zhu2026visualflip}. Consistency across views can also
coexist with error \citep{bhat2026consistent}. SAGE
\citep{liu2026sage} and \emph{The Art of Interrogation}
\citep{uscidda2026interrogation} use geometric and linguistic consistency
in post-training; the latter uses paired verifiers on image and question
transformations.
Our pairs are evaluation inputs. Scoring both the update and the two
individual verdicts allows a change in answer agreement to be distinguished
from a change in joint correctness.

Visual Credit Audit \citep{liu2026vca} asks whether the benchmark image
increases support for a model's declared decision relative to text-only
and blank inputs, using labels to compute dependence-credited correctness
(D-CC) and testing response to relation-specific evidence in separate
contrasts. MATS \citep{thube2025mats} examines whether models accept
statements contradicted by an image, using its Spatial Consistency Score
(SCS) and Incorrect Agreement Rate (IAR) to characterize truth bias. The
present audit follows decoded true/false verdicts from a base checkpoint
through repeated LoRA runs on VSR. Its label-conditional counts show which
responses become more frequent under each input format, and its paired
outcomes show how often the original and edited verdicts match their
assigned labels. These measurements address changes during adaptation;
they provide neither decision-support scores nor independent verification
of the edited labels.

Spatial performance can also change through inference-time attention
adjustment, as in AdaptVis \citep{chen2025adaptvis}.
Other interventions directly target visual reliance through contrastive
hard negatives \citep{zafar2026coral} or evidence-aware distillation
\citep{qian2026medopd}. Our contribution is the empirical comparison of
established controls across repeated runs of an ordinary LoRA recipe.

\section{Data and methods}

\subsection{Evaluation rows, training data and checkpoints}

The evaluation uses 2,195 statements over 1,874 source images from the
test partition of \texttt{cambridgeltl/vsr\_random}. We use ``zero-shot''
to denote the base checkpoint before the task-specific adapter is applied.
Each seeded family uses the same 2,000-row general training manifest,
sampled by the builder from the VSR \emph{train} split of
\texttt{cambridgeltl/vsr\_random}, with a frozen 95/5
training/validation split at seed 42 (1,900 training and 100 validation
rows). A sentence in the campaign specification describing test-split
sampling is a documentation error: the builder code loads the train split,
and a row-level comparison of the realized manifest against the 2,195
evaluation rows finds zero overlapping image--statement pairs, with or
without label. The evaluation is therefore exact-example disjoint from
training. It is not image-disjoint: 521 of 2,195 evaluation rows (23.7\%,
399 distinct images) share a source image with a different statement in the
full manifest, and 491 rows (22.4\%, 380 distinct images) share one with
the reconstructed 1,900-row training partition. Accuracy changes below
measure adaptation to held-out statements, some on previously seen images,
not generalization to unseen images.

Fresh training seeds are 101, 202 and 303. They vary training randomness
while keeping manifest membership and the training/validation assignment
fixed. The seeded recipe uses two epochs, AdamW at learning rate $10^{-4}$
with weight decay 0.01, a linear schedule with 10\% warmup, gradient
clipping at 1.0, LoRA rank $r=8$, scaling parameter $\alpha=16$, dropout
0.05, bf16 and gradient checkpointing; only answer tokens are supervised.
The adapters target the query, key, value and output projections.
Effective batch size is 1 at 7B and 16 at 2B, so the logged runs take
3,800 optimizer steps at 7B and 237 at 2B. Cross-family contrasts therefore
confound model family with update count and implementation, and are
descriptive only. Each earlier
adapter follows its family's recipe and appears separately in the tables.
The Qwen3-VL-8B extension has one tuned run.

Evaluation uses a fixed true/false prompt, greedy decoding and at most five
new tokens. The campaign documents a 392-pixel long-side evaluation cap;
model-specific preprocessing and attention paths matter when comparing
families. All reported predictions parsed as binary verdicts, with zero
invalid predictions in every evaluated condition.

\subsection{Image controls and the matched-image advantage}

The normal condition pairs each statement with its source image. Shuffle
substitutes another image using a fixed cycle derangement of the example
IDs (seed 20260810). We verified the frozen mapping against the saved
predictions: no statement keeps its own example (0/2,195 fixed points) and
none receives another statement's copy of its own source image (0/2,195
same-source-image substitutions). Blank supplies a uniform mid-gray
(RGB 128,128,128) $448\times448$ image passed through the same
preprocessing path, including the 392-pixel long-side cap, as matched and
shuffled images; it is an input to the vision pathway, not a disabling of
it.
Text-only presents the statement without an image. Each available
condition uses all 2,195 statements and retains the original reference
label. In particular, shuffle accuracy measures how often a verdict under
substitution agrees with the label for the matched image. The substitute
image may change the truth of the statement.

Let $A$ denote matched accuracy, $S$ shuffled accuracy, and $G=A-S$ the
matched-image advantage for this mapping. For a tuned checkpoint $t$ and
its zero-shot baseline $0$,
\begin{equation}
 \Delta G=(A_t-S_t)-(A_0-S_0)=\Delta A-\Delta S,
 \qquad \Delta S=\Delta A_{\mathrm{shuffle}}.
 \label{eq:gap}
\end{equation}
The identity is elementary and is not claimed as a new metric or result;
it only disciplines interpretation of the empirical contrasts. It also
holds when the within-family contrasts are averaged over seeds. Only the shuffled component can make the change in the gap depart
from the matched gain. Blank and text-only have separate measurements.
The Qwen3 extension includes normal and shuffle only among these four
conditions.

\subsection{Paired transformations and scoring}

Each pair contains an original example and a version with either the text
or the image changed. The scoring rules are as follows.

\begin{itemize}
\item \textbf{Relation substitution (relcomp, 666 pairs).}
The image stays fixed. A relation is replaced with its designated
complement and the reference label is reversed. Whether each edited
sentence expresses the assumed complement has not been independently
human-validated.
\item \textbf{Facing antonym (facingcomp, 103 pairs).}
The text changes between \emph{facing} and \emph{facing away}. A sideways
object can satisfy neither description. The directly interpretable
quantity is the rate at which the prediction changes. For completeness
we retain the archived joint score against the imposed reversed label.
It cannot establish that the two verdicts are logically or visually
correct. Qwen3 has no facing-antonym observations.
\item \textbf{Horizontal reflection.}
The image is mirrored and the statement stays fixed. The scoring rule
reverses the reference label on 245 left/right pairs (reflection flip).
It retains the label on 421 vertical or depth pairs (reflection
invariant). These transformed labels also lack independent human
validation.
\end{itemize}

Write $p,p'$ for the two predictions and $y,y'$ for the assigned labels.
Compliance counts $p'\ne p$ on a flip pair and $p'=p$ on an invariant
pair. Joint correctness counts $(p,p')=(y,y')$. With binary answers, a
compliant pair is either jointly correct or wrong on both members under
the assigned labels. Thus compliance minus joint correctness is the
both-wrong-consistent rate. Transformed accuracy counts $p'=y'$ regardless
of the original prediction. For facing pairs, ``compliance'' and ``joint''
in the tables refer strictly to answer change and joint agreement with
the imposed labels.

\subsection{Uncertainty}

We use paired percentile 95\% bootstrap intervals. Each of 10,000
replicates resamples source images with replacement and keeps statements
from the same source image together. Checkpoints and conditions in a
contrast receive the same resample. Pooled fresh-seed estimates average
the three within-family contrasts against their common zero-shot baseline
inside each replicate. The rescore uses bootstrap seed 20261215. The
intervals describe image-sampling uncertainty conditional on the observed
training runs and fixed controls. We report training-seed standard
deviations separately. Intervals are pointwise across the reported
outcomes. Earlier adapters enter descriptive comparisons only.

\section{Results}

\subsection{Matched accuracy and the fixed-shuffle gap}

Table~\ref{tab:controls} gives the component scores. At 7B the zero-shot
model answers 1690/2195 statements correctly with the matched image and
1017/2195 under shuffle. The earlier 7B adapter scores 1809/2195 under
the present matched-image evaluation. Matched accuracy increases in all
three fresh runs of each family. The mean increase is $+5.06$ percentage
points (pp), 95\% CI $[3.53,6.61]$, at 7B and $+3.16$ pp
$[1.98,4.32]$ at 2B. The respective across-seed standard deviations are
0.46 and 0.09 pp.

\begin{table}[tbp]
\centering\small
\caption{Accuracy against the original VSR labels (\%) on 2,195
statements per available condition. Dashes denote conditions not run.}
\label{tab:controls}
\begin{tabular}{llrrrr}
\toprule
Family & Checkpoint & Normal & Shuffle & Blank & Text-only\\
\midrule
Qwen2-VL-7B & Zero-shot & 77.0 & 46.3 & 46.2 & 46.2\\
 & Earlier & 82.4 & 47.2 & 46.5 & 48.3\\
 & Seed 101 & 82.5 & 47.0 & 46.4 & 47.7\\
 & Seed 202 & 81.5 & 47.1 & 46.7 & 49.2\\
 & Seed 303 & 82.1 & 46.8 & 46.2 & 48.0\\
\midrule
SmolVLM2-2.2B & Zero-shot & 73.6 & 46.9 & 46.7 & 53.6\\
 & Earlier & 76.5 & 46.7 & 46.8 & 53.6\\
 & Seed 101 & 76.7 & 46.6 & 46.3 & 53.9\\
 & Seed 202 & 76.9 & 47.3 & 46.7 & 53.7\\
 & Seed 303 & 76.8 & 46.9 & 46.6 & 53.8\\
\midrule
Qwen3-VL-8B & Zero-shot & 81.4 & 46.7 & -- & --\\
 & Tuned & 84.6 & 46.4 & -- & --\\
\bottomrule
\end{tabular}
\end{table}

At 7B, shuffle accuracy increases by $+0.65$ pp $[0.01,1.30]$.
Subtracting that contrast from the matched gain at full precision gives
$\Delta G=+4.40$ pp $[2.77,6.05]$. At 2B the fresh shuffle accuracies
range from 0.4661 to 0.4729. Their pooled change is $0.00$ pp
$[-0.69,0.70]$, and $\Delta G=+3.16$ pp $[1.84,4.50]$. At reported
precision, the 2B gap gain and matched gain have the same point estimate.
Their intervals differ because the shuffled outcomes also vary across
image resamples. Across-seed standard deviations for $\Delta S$ and
$\Delta G$ are 0.14 and 0.54 pp at 7B, and 0.34 and 0.26 pp at 2B.
The single Qwen3 run gives $\Delta A=+3.23$ pp $[1.84,4.61]$,
$\Delta S=-0.32$ pp $[-0.91,0.27]$ and $\Delta G=+3.55$ pp
$[2.09,5.03]$.

On the image-disjoint sensitivity subset---the 1,674 rows (1,475 source
images) whose source image appears nowhere in the full 2,000-row manifest,
with the frozen shuffle mapping unchanged---matched gains persist:
$\Delta A=+4.56$ pp $[2.74,6.37]$ at 7B and $+2.75$ pp $[1.41,4.07]$ at
2B, with gap gains $\Delta G=+3.58$ $[1.69,5.48]$ and $+2.91$
$[1.40,4.43]$ pp. The gains are somewhat smaller than on the full set and
are not driven by the 521 image-overlap rows, where $\Delta A$ is $+6.65$
(7B) and $+4.48$ (2B) pp with wider intervals; the overlap subset is
selected, not randomized, so this contrast is not a causal familiarity
effect. Verdict transitions on matched inputs show the net gain is a
difference of larger flows: averaged over fresh seeds at 7B, 227.7 rows
move wrong-to-right and 116.7 right-to-wrong (net $+111.0$ of 2,195),
fixing 44.0--46.5\% of zero-shot errors while breaking 6.3--7.2\% of
zero-shot-correct rows; at 2B the means are 132.3 and 63.0 (net $+69.3$),
fixing 20.6--25.0\% and breaking 3.2--4.6\%.

\subsection{Blank-image and text-only performance}

Blank accuracy is close to shuffled accuracy in both seeded families
(Table~\ref{tab:controls}). Its pooled change is $+0.23$ pp
$[-0.88,1.38]$ at 7B and $-0.15$ pp $[-0.82,0.50]$ at 2B.
Similar aggregate accuracies allow different predictions on individual
rows.

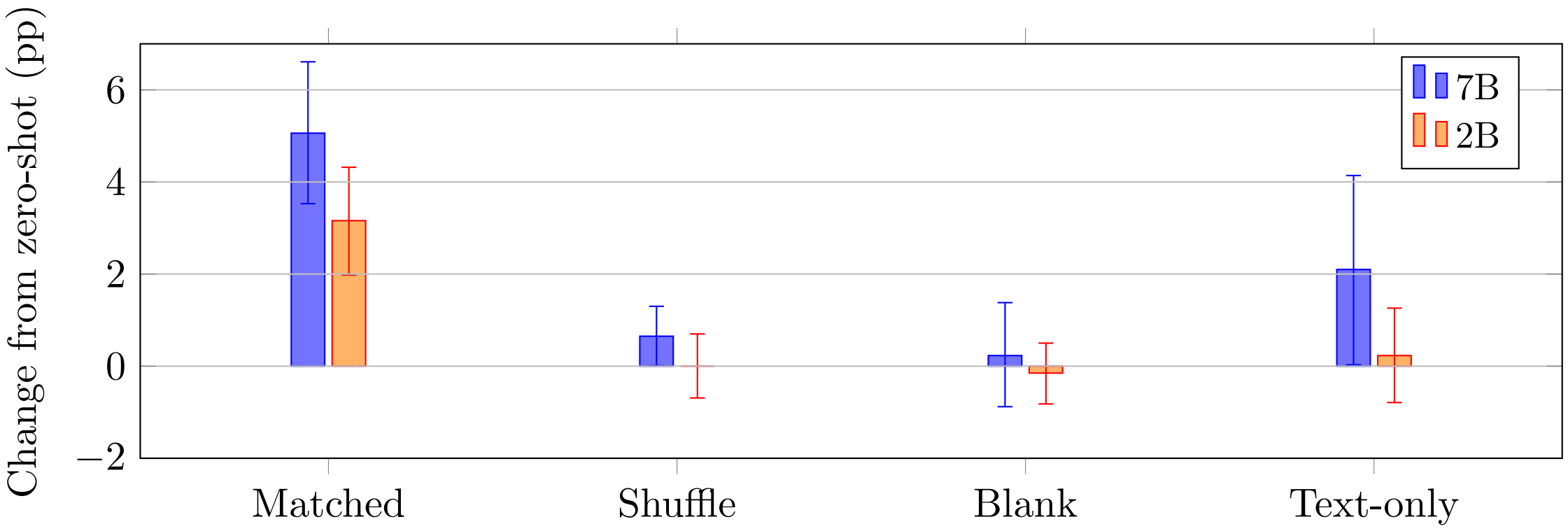
\begin{figure}[tbp]
\centering
\begin{tikzpicture}
\begin{axis}[
 ybar,bar width=9pt,width=.91\textwidth,height=5.5cm,
 ylabel={Change from zero-shot (pp)},
 symbolic x coords={Matched,Shuffle,Blank,Text-only},
 xtick=data,ymin=-2,ymax=7,ymajorgrids=true,
 enlarge x limits=.18,legend pos=north east,
 legend style={font=\small},axis on top]
\addplot+[fill=blue!55,error bars/.cd,y dir=both,y explicit]
 coordinates {
 (Matched,5.06) += (0,1.55) -= (0,1.53)
 (Shuffle,0.65) += (0,0.65) -= (0,0.64)
 (Blank,0.23) += (0,1.15) -= (0,1.11)
 (Text-only,2.10) += (0,2.04) -= (0,2.07)};
\addplot+[fill=orange!60,error bars/.cd,y dir=both,y explicit]
 coordinates {
 (Matched,3.16) += (0,1.16) -= (0,1.18)
 (Shuffle,0.00) += (0,0.70) -= (0,0.69)
 (Blank,-0.15) += (0,0.65) -= (0,0.67)
 (Text-only,0.23) += (0,1.03) -= (0,1.02)};
\legend{7B,2B}
\end{axis}
\end{tikzpicture}
\caption{Mean fresh-seed accuracy changes and paired image-cluster
95\% intervals. Within each family the first two bars are the terms
whose difference gives the change in matched-image advantage.}
\label{fig:controls}
\end{figure}

At 7B, text-only accuracy rises from 46.2\% to 47.7--49.2\% across
fresh runs, a pooled change of $+2.10$ pp $[0.03,4.14]$. Fine-tuning
therefore changes performance even when evaluated without an image.
The contrast gives no estimate of how much language contributes to the
matched-image gain. At 2B, zero-shot text-only accuracy is 53.6\%,
above shuffle (46.9\%) and blank (46.7\%). For context, 1,181 of the
2,195 labels are true, so an always-true response already attains
$1181/2195$ accuracy. The pooled 2B text-only change is $+0.23$ pp
$[-0.79,1.26]$. Figure~\ref{fig:controls} shows all four contrasts on
the same scale.

Aggregate control scores conceal near-complete answer collapse, which the
row-level predictions make explicit. At 7B zero-shot, the true-answer rate
is 40.8\% matched but 1.0\% under shuffle and 0.0\% under both blank and
text-only: the blank and text-only conditions answer \emph{false} on every
row, so their 46.2\% is exactly the always-false baseline
($1014/2195$). After tuning the true rate rises only to 3.4--3.8\%
(shuffle), 8.0--9.7\% (blank) and 24.7--30.1\% (text-only), and balanced
accuracy stays at 49.2--50.7\% in all three controls, against a pooled matched balanced accuracy of 82.0\% (mean of
true-label recall 82.7\% and false-label recall 81.3\% after tuning,
from 66.6\% and 89.2\% zero-shot). At 2B the collapse is toward \emph{true} without an image
(76.4\% true zero-shot text-only, 81.8--85.1\% tuned) and toward
\emph{false} under shuffle and blank (true rates 6.0--12.7\%); balanced
accuracy is likewise 49.3--51.6\% in every control. Item-level agreement
between shuffle and blank predictions is 99.0\% (7B zero-shot) and
88.2--93.2\% across the remaining seeded checkpoints, so the two controls
largely elicit the same collapsed response rather than independent
evidence. Control accuracy here primarily tracks which single answer a
checkpoint defaults to, relative to the 53.8\% true-label share.

\subsection{Relation substitution}

Table~\ref{tab:pairs} compares each tuned outcome with its own family's
zero-shot baseline. At 7B, relcomp compliance rises from 50.6\% to
65.5--66.5\% (about 66.1\% pooled). The pooled changes in compliance
and joint correctness are $+15.52$ and $+13.01$ pp. At 2B, compliance
rises from 46.8\% to 49.8--51.1\% (about 50.4\% pooled), with changes
of $+3.60$ pp in compliance and $+6.01$ pp in joint correctness. In
the Qwen3 run the respective gains are $+4.95$ and $+4.80$ pp.
Compliant answers can still be wrong on both members under the assigned
labels. This occurs on about 8.6\% of fresh-seed pairs at 7B and about
10.0\% at 2B. Writing $W=C-J$ for the both-wrong-consistent rate,
$\Delta W=\Delta C-\Delta J$ decomposes each joint gain. On relcomp,
$\Delta W$ is $+2.50$ pp at 7B and $-2.40$ pp at 2B: the 7B model becomes
more compliant while also agreeing on the wrong pair more often, whereas
the 2B joint gain exceeds its compliance gain. On reflection flip,
$\Delta W$ is $+0.14$ pp (7B) and $-2.04$ pp (2B). On reflection-invariant
pairs it is $-8.95$ pp (7B) and $-2.77$ pp (2B): agreement barely moves,
but the both-missed share falls. These are derived
point estimates from Table~\ref{tab:pairs}; we do not attach separate
intervals to them.

\begin{table}[tbp]
\centering\small
\caption{Paired outcomes. $C_0$ is zero-shot compliance (\%) and $C_t$
is the fresh-seed range (\%), or the single tuned value for Qwen3.
Changes in answer change/agreement ($C$) and both-assigned-labels-matched ($J$) are in pp
with paired image-cluster 95\% intervals. For facing, $C$ is the
answer-change rate and $J$ scores the imposed reversed label.}
\label{tab:pairs}
\resizebox{\textwidth}{!}{%
\begin{tabular}{llrrrr}
\toprule
Subset & Family & $C_0$ & $C_t$ & $\Delta C$ & $\Delta J$\\
\midrule
Relcomp ($n=666$) & 7B & 50.6 & 65.5--66.5 & +15.52 [12.33,18.72] & +13.01 [10.32,15.89]\\
 & 2B & 46.8 & 49.8--51.1 & +3.60 [0.70,6.46] & +6.01 [3.54,8.47]\\
 & Qwen3-8B & 60.8 & 65.8 & +4.95 [2.10,7.91] & +4.80 [2.29,7.32]\\
Facingcomp ($n=103$) & 7B & 35.0 & 66.0--68.9 & +32.69 [22.55,42.90] & +27.51 [18.77,36.54]\\
 & 2B & 62.1 & 51.5--54.4 & $-9.39$ [$-17.78$,$-0.99$] & $-5.50$ [$-12.70$,1.31]\\
Reflection flip ($n=245$) & 7B & 61.6 & 64.9--69.0 & +5.17 [1.07,9.50] & +5.03 [1.52,8.64]\\
 & 2B & 31.8 & 34.3--37.1 & +4.08 [$-0.94$,9.01] & +6.12 [1.50,10.70]\\
 & Qwen3-8B & 62.0 & 69.4 & +7.35 [2.86,12.15] & +7.76 [3.60,12.24]\\
Reflection invariant ($n=421$) & 7B & 89.1 & 89.3--90.0 & +0.48 [$-2.97$,3.99] & +9.42 [5.38,13.52]\\
 & 2B & 88.4 & 88.6--89.3 & +0.63 [$-2.44$,3.75] & +3.40 [0.63,6.23]\\
 & Qwen3-8B & 90.7 & 94.3 & +3.56 [0.70,6.60] & +4.99 [1.65,8.43]\\
\bottomrule
\end{tabular}}
\end{table}

The four mutually exclusive pair outcomes (both assigned labels matched,
both missed, exactly one matched) decompose these changes. On relcomp at
7B, both-matched rises 44.6\% to 57.6\% while both-missed also rises
6.0\% to 8.5\% ($\Delta W=+2.50$ pp from unrounded counts); at 2B
both-matched rises 34.5\% to 40.5\% and both-missed falls 12.3\% to
9.9\%. On reflection-invariant pairs, both-missed falls 23.5\% to 14.6\%
at 7B and 23.5\% to 20.7\% at 2B while agreement barely moves. Comparing
controls directly, the shuffle-gap gain exceeds the text-only-gap gain by
$\Delta T-\Delta S=+1.44$ pp at 7B and $+0.23$ pp at 2B, with paired
intervals spanning zero in both families, so these data do not resolve
which control's gap widened more.

\subsection{Horizontal reflection}

On the 245 pairs scored with a flip rule, joint correctness rises by
$+5.03$ pp at 7B and $+6.12$ pp at 2B. At 7B, compliance rises by
$+5.17$ pp, while the change in accuracy on the mirrored image alone
is $+1.36$ pp $[-1.23,3.99]$. At 2B, mirrored-image accuracy rises
by $+4.90$ pp $[1.10,8.81]$. The corresponding compliance change is
$+4.08$ pp $[-0.94,9.01]$. Even after tuning, 2B changes its verdict
on only about 35\% of these pairs. An increase in the proportion of
jointly correct pairs therefore coexists with frequent failure to
perform the prescribed update.

On the 421 pairs scored with an invariant rule, zero-shot agreement is
already 89.1\% at 7B and 88.4\% at 2B. Pooled agreement changes by
$+0.48$ and $+0.63$ pp, respectively, with both intervals spanning
zero. Joint correctness increases by $+9.42$ and $+3.40$ pp. Under
the binary scoring rule, more pairs now agree on the assigned correct
answer and fewer agree on the wrong answer. The Qwen3 run differs from
the two seeded families in showing a positive invariant-compliance
contrast whose interval excludes zero (Table~\ref{tab:pairs}).

\section{Discussion}

The matched-image gain accounts for most of the widening of the
fixed-shuffle gap at 7B and all of it at reported precision at 2B. At 7B,
shuffled accuracy itself rises by 0.65 pp $[0.01,1.30]$, which makes the
gap gain smaller than the matched gain. At 2B, the pooled shuffled change
is 0.00 pp $[-0.69,0.70]$. That point estimate permits changes in
individual answers that offset one another. In both families the
substitute-image verdict is scored against the original photograph's
label. A substitute may change the objects, the setting, and the truth of
the statement at the same time. The image-disjoint sensitivity analysis
shows the matched and gap gains persist, somewhat smaller, on rows whose
source image is absent from the manifest.

Blank and text-only inputs show why the answer distribution matters. At
7B, the base checkpoint's 46.2\% accuracy in both conditions is exactly
the score obtained by answering false on all 2,195 rows. After tuning,
true answers become more frequent, particularly when the image is omitted
(pooled true rate 27.7\% text-only vs 8.8\% blank; balanced accuracy
50.0\% and 49.6\%). At 2B, the base checkpoint already answers true on
76.4\% of text-only inputs, while false predominates under shuffle and
blank. Thus even the direction of the preferred verdict depends on how
visual information is withheld. The 7B text-only gain of 2.10 pp
$[0.03,4.14]$ describes a change under that prompt and input format, and
it weakens on the image-disjoint subset ($+1.71$ pp, interval spanning
zero); it does not estimate a language contribution to the matched-image
gain.

The edited pairs show why answer agreement also needs a reference point.
For relation substitutions, the answer-change rate rises by 15.52 pp at
7B and 3.60 pp at 2B. The proportion matching both assigned labels rises
by 13.01 and 6.01 pp, respectively. At 7B, some of the increase in answer
changing therefore appears in pairs for which both verdicts disagree with
their assigned labels. For reflection-invariant statements, agreement
changes by only 0.48 and 0.63 pp, while the proportion matching both
assigned labels rises by 9.42 and 3.40 pp. These estimates distinguish
the frequency of agreement from the quality of that agreement under the
scoring rule. How accurately the rule describes the edited photographs
remains unresolved.

\section{Limitations}

The evaluation covers one VSR partition and one training manifest. The
full manifest shares no exact image--statement pair with the 2,195
evaluation rows. It shares source images with 521 rows (23.7\%, 399
distinct images); the reconstructed training partition shares source
images with 491 rows (22.4\%, 380 distinct images). Full-set estimates
therefore describe held-out statements on a mixture of familiar and
unfamiliar source images; the image-disjoint sensitivity subset addresses
manifest-image familiarity only. Image overlap is assessed against the
task-specific manifest, and the audit does not establish the contents of
model pretraining.

All shuffled evaluations use one fixed mapping. No statement retains its
source image, but the substitute can change the named entities as well as
their spatial relation. No additional shuffles were evaluated, so the
reported intervals omit variation across mappings. No entity-matched
distractors were evaluated, so sensitivity to object identity and to the
queried relation remain unresolved. Blank and text-only scores depend on
the model's response to the input format, and there is no separately
trained text-only adapter. Control balanced accuracy near 50\% means
control accuracies should not be read as graded visual sensitivity.

The transformed labels were assigned by rule and lack independent
pair-level human validation. Reversing a label assumes the edit reverses
the truth of the statement in that image; retaining a label after
reflection assumes the relevant interpretation survives the reflection.
Paired scores measure agreement with those assignments. For the 103
facing-antonym pairs, an object viewed sideways can make both descriptions
false; the appendix therefore interprets only the observed answer-change
rate and retains the archived imposed-label score for traceability.

The three fresh seeds vary training randomness on a fixed split. Paired
image-cluster intervals are pointwise and conditional on those runs and
controls. The 7B and 2B recipes take 3,800 and 237 optimizer steps and use
family-specific implementations, so between-family differences cannot be
attributed to parameter count. Earlier adapters are descriptive
comparisons. The single Qwen3-VL-8B run lacks seed replication and
blank-image, text-only and facing-antonym conditions. No equivalence
inference is made.

\section{Conclusion}

Across three fresh LoRA runs in each family, accuracy increased on matched
VSR image--statement pairs, including on rows whose source image is absent
from the training manifest. Shuffled accuracy changed little, so the
widening of the fixed-shuffle gap closely followed the matched gain. The
individual verdicts add an important qualification. With visual
information withheld, checkpoints often preferred one answer, and that
preference depended on whether the model received a substitute image, a
blank image, or no image. On edited pairs, tuning increased answer changes
after relation substitution. On reflection-invariant statements, the
clearest change was in how often two agreeing verdicts matched the
assigned label. Together these results describe how the evaluated
checkpoints changed on this partition. Claims about recognition of a
specific spatial relation require distractors that preserve the entities
and edits whose truth has been checked against the image.

\appendix

\section{Checkpoint-level paired outcomes}

Table~\ref{tab:appendix} reports the zero-shot baseline, earlier adapter
and each fresh run separately. The contrasts in Table~\ref{tab:pairs}
use unrounded row counts.

\begin{table}[htbp]
\centering\small
\caption{Compliance / joint correctness (\%) against assigned labels.
In the facing column these are the answer-change rate and joint agreement
with the imposed labels. A dash denotes a condition not run.}
\label{tab:appendix}
\begin{tabular}{llrrrr}
\toprule
Family & Checkpoint & Relcomp & Facingcomp & Refl.\ flip & Refl.\ invariant\\
\midrule
7B & Zero-shot & 50.6/44.6 & 35.0/26.2 & 61.6/53.9 & 89.1/65.6\\
 & Earlier & 67.7/58.7 & 70.9/57.3 & 68.6/59.6 & 90.3/77.0\\
 & Seed 101 & 66.4/57.8 & 68.0/52.4 & 64.9/58.0 & 89.3/75.8\\
 & Seed 202 & 65.5/57.1 & 66.0/53.4 & 69.0/60.4 & 89.3/74.1\\
 & Seed 303 & 66.5/58.0 & 68.9/55.3 & 66.5/58.4 & 90.0/75.1\\
\midrule
2B & Zero-shot & 46.8/34.5 & 62.1/39.8 & 31.8/25.3 & 88.4/64.8\\
 & Earlier & 50.2/40.4 & 55.3/34.0 & 34.7/29.8 & 89.1/67.7\\
 & Seed 101 & 49.8/40.1 & 54.4/34.0 & 34.3/30.6 & 89.1/67.5\\
 & Seed 202 & 50.5/40.7 & 51.5/35.0 & 36.3/31.4 & 88.6/68.6\\
 & Seed 303 & 51.1/40.8 & 52.4/34.0 & 37.1/32.2 & 89.3/68.6\\
\midrule
Qwen3-8B & Zero-shot & 60.8/54.1 & -- & 62.0/57.1 & 90.7/73.9\\
 & Tuned & 65.8/58.9 & -- & 69.4/64.9 & 94.3/78.9\\
\bottomrule
\end{tabular}
\end{table}

\section{Facing-antonym substitutions (appendix)}

At 7B the answer-change rate rises from 35.0\% to 66.0--68.9\% across
fresh seeds, a pooled change of $+32.69$ pp. At 2B it falls from
64/103 (62.1\%) to 54.4\%, 51.5\% and 52.4\%, respectively, a pooled
change of $-9.39$ pp. The earlier 2B adapter gives 55.3\%. These are
opposite directions of observed change on the same 103 substitutions.
The $+27.51$ and $-5.50$ pp joint-score changes in
Table~\ref{tab:pairs} use the imposed reversal. Where the image makes
both statements false, a correct model could retain its verdict and
fail this scoring rule.

\section{Reproducibility notes}

The seeded model identifiers are \path{Qwen/Qwen2-VL-7B-Instruct}
and \path{HuggingFaceTB/SmolVLM2-2.2B-Instruct}. The extension uses
Qwen3-VL-8B-Instruct. The training manifest
(\path{data/manifests/general_train.jsonl}, 2,000 rows) has SHA-256
\path{8c1b0c471fbeaf4d65857a10f532fb53d1931313c1d4f00e1ac7c02dca0f78d2};
its builder samples the VSR train split, and the six seed training logs
name the same manifest with the 1,900/100 split at seed 42. Training seeds for the fresh runs come from the
campaign specification. Prediction CSV fields for model revision and
training seed are unpopulated. The records therefore identify the fresh
runs by campaign assignment but do not pin immutable model revisions.

The documented prompt asks the model to look at the image, presents the
quoted statement, asks whether it is true or false, and requests exactly
one word, True or False. The parser normalizes responses and recognizes
true/false variants. The frozen protocol records hashes for the prompt
and parser, along with the ordered example IDs, transformation eligibility
and exact shuffle mapping. The shuffle permutes eligible IDs with
\texttt{random.Random(seed)} and maps each ID to the next one in the cycle.

The rescore uses saved row-level predictions. For the Qwen3 files, which
lack source-image IDs, the rescore joins example IDs to the 7B normal
rows and checks reference-label agreement before assigning image
clusters. Row-level predictions, the training manifest, and the rescore and final-analysis scripts are retained with the project records and will be released with the public version; no public artifact locator is claimed in this draft. All changes are computed before rounding. Consequently,
subtracting displayed percentages can differ from the reported contrast
in its last digit.

\bibliographystyle{plainnat}
\bibliography{references}
\end{document}